\documentclass[10pt,twocolumn,letterpaper]{article}

\usepackage[pagenumbers]{cvpr} 

\usepackage[T1]{fontenc}

\usepackage{float}
\usepackage{placeins}
\usepackage{colortbl}
\makeatletter
\renewcommand{\paragraph}{\@startsection{paragraph}{4}{\z@}%
  {4pt}{-1em}{\normalfont\normalsize\bfseries}}
\makeatother

\makeatletter
\@ifpackageloaded{lineno}{%
  \IfFormatAtLeastTF{2025-06-01}{%
    \RemoveFromHook{build/column/before}[lineno]
    \AddToHook{build/column/after}[cvpr-lineno-column]{%
      \setbox\@outputbox\vbox{%
        \boxmaxdepth\@maxdepth
        \protected@write\@auxout{}{%
          \string\def\string\@LN@column{\if@firstcolumn1\else2\fi}%
        }%
        \box\@outputbox
      }%
    }%
  }{}%
}{}
\makeatother

\newcommand{\oursSRtwenty}{58.98\%}
\newcommand{\oursCRtwenty}{6.55\%}
\newcommand{\oursSPLtwenty}{48.82\%}

\definecolor{cvprblue}{rgb}{0.21,0.49,0.74}
\usepackage[breaklinks,colorlinks,allcolors=cvprblue]{hyperref}

\def\confName{CVPR}
\def\confYear{2027}

\title{WAVE-Nav: Weather-Aware Visual Forecasting for UAV Object Navigation}
\hypersetup{
  pdftitle={WAVE-Nav: Weather-Aware Visual Forecasting for UAV Object Navigation},
  pdfauthor={Yunkai Yang, Leyuan Fang, Wei Fu, Yinglong Yan}
}

\author{Yunkai Yang\quad Leyuan Fang\quad Wei Fu\quad Yinglong Yan\thanks{Corresponding author: \href{mailto:yanyl@hnu.edu.cn}{yanyl@hnu.edu.cn}.}\\
Hunan University
}

\makeatletter
\apptocmd{\@maketitle}{
\par\noindent
\begin{minipage}{\textwidth}
  \centering
  \captionsetup{hypcap=false}
  \includegraphics[width=0.90\textwidth,pagebox=cropbox,clip]{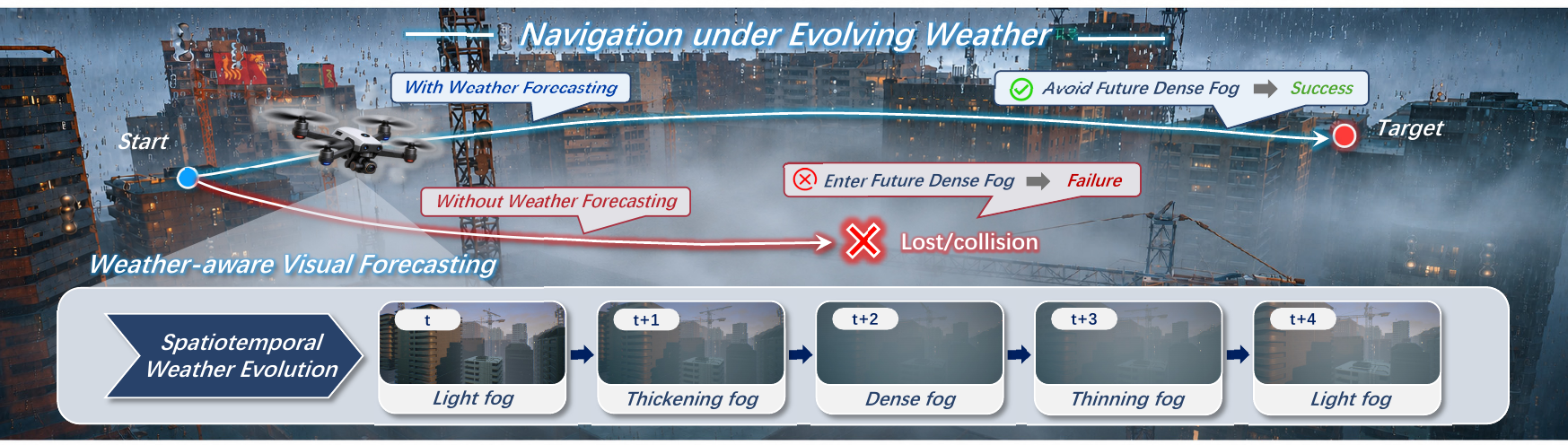}
  \captionof{figure}{\textbf{Navigation under evolving weather.} Conceptual routes illustrate how anticipating dense fog can guide action selection. The lower sequence depicts changing visibility, motivating action-conditioned scene--weather forecasting.}
  \label{fig:navigation-challenge}
\end{minipage}
\par\vspace{2pt}
}{}{%
  \PackageError{wave-nav}{Unable to attach the first-page teaser}{}%
}
\makeatother

\begin{document}
\maketitle
\begin{abstract}
UAV object navigation with image-specified goals guides drones toward target objects, supporting tasks such as search and rescue and infrastructure inspection.
In real-world applications, UAVs often operate under adverse conditions such as rain, snow, fog, and low light, which severely affect visual perception and path planning.
Existing methods mainly restore degraded observations or adapt perception and decision-making using current weather cues.
However, they do not explicitly forecast how visual degradation evolves under candidate UAV actions.
To address this issue, we propose WAVE-Nav, a weather-aware world model that predicts future visual conditions to guide UAV navigation.
First, we introduce a Static--Dynamic Weather Representation to capture current visual degradation and its temporal changes.
Second, we develop a Scene--Weather Joint World Model to predict future scene and weather features under candidate actions.
Third, we design Weather-Aware Action Evaluation to select actions based on predicted weather changes, goal progress, and geometric constraints.
We also introduce AW-UON, a dataset with over 25,000 trajectories across 19 environments under single and mixed adverse conditions.
Experiments show improved navigation success and fewer collisions compared with evaluated baselines, while real-world UAV tests further demonstrate its practical potential.
Our code and dataset will be publicly available.
\end{abstract}
    
\section{Introduction}
\label{sec:intro}

UAV object navigation guides drones toward specified targets while avoiding obstacles.
We study image-goal navigation, which specifies the target through a reference image~\cite{zhu2026uanwm,zhu2017target} and supports search and rescue and infrastructure inspection~\cite{scaramuzza2014vision,schedl2021autonomous}.
Rain, snow, fog, and low light can obscure obstacles, alter target appearance, and reduce visibility, impairing perception and planning~\cite{sakaridis2021acdc,wen2025weatherprompt}.
Their effects vary across space and time as UAVs move, requiring adaptation throughout navigation.

\begin{figure*}[!t]
  \centering
  \includegraphics[width=\textwidth,pagebox=cropbox,clip]{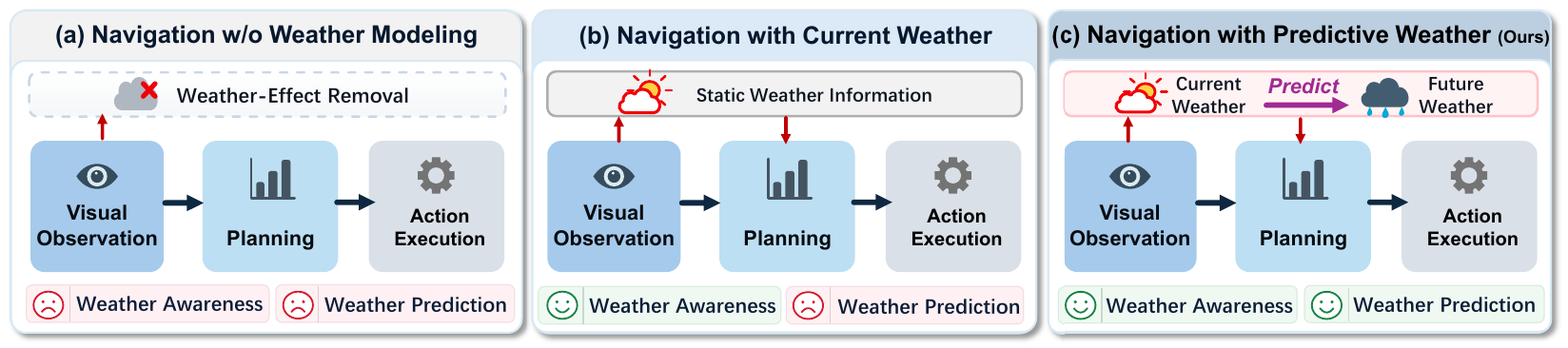}
  \caption{\textbf{Weather information for navigation.} Conceptual comparison of no explicit weather state, current-condition cues, and action-conditioned forecasts in WAVE-Nav.}
  \label{fig:onecol}
  \label{fig:weather-comparison}
\end{figure*}

Image restoration and weather-invariant feature learning treat weather as interference~\cite{valanarasu2022transweather,yang2023viwsnet,zhang2026flowdec}; they can improve visual quality but prioritize scene recovery over weather dynamics.
Other methods adapt perception and decision-making using current weather categories or descriptions~\cite{wen2025weatherprompt,spanogianopoulos2026e2etrads}.
These approaches do not explicitly forecast degradation under candidate UAV actions; even the same fog category can imply different visibility across locations.
The link between future observation quality and action selection therefore remains underexplored.

We therefore represent current weather effects and their temporal changes as a dynamic state alongside scene information.
As illustrated in Fig.~\ref{fig:navigation-challenge}, rain and snow can cause changing occlusions, while fog and low light can alter visibility across locations and viewpoints~\cite{narasimhan2002atmosphere,sakaridis2021acdc}.
An action that reduces target distance may also lead into a poorly visible region.
Weaker visual evidence can complicate subsequent decisions despite immediate progress toward the target.
Navigation must therefore consider how each motion changes the conditions under which the UAV will observe and act next.
Predicting scene and weather features under candidate actions lets the UAV account for both target progress and expected visual conditions.

Motivated by this insight, we propose WAVE-Nav, a weather-aware world model that predicts future visual conditions to guide UAV navigation, as shown in Fig.~\ref{fig:weather-comparison}.
Our framework consists of three main components.
First, we introduce Static--Dynamic Weather Representation (SDWR), which separates scene features from weather effects and captures both current visual degradation and its temporal changes.
Second, we develop a Scene--Weather Joint World Model (SW-JWM) to predict future scene and weather features under candidate actions, using scene information to guide weather prediction.
Third, we design Weather-Aware Action Evaluation (WAAE) to select actions by considering predicted weather changes, goal progress, and geometric constraints.
Together, these components connect weather representation, future prediction, and action evaluation within a unified navigation framework.

To support training and evaluation under adverse conditions, we construct AW-UON with 25,005 condition-specific trajectories across 19 environments, including a paired five-condition subset of 22,165 trajectories.
Built using AirSim~\cite{shah2018airsim} with environments from AerialVLN~\cite{liu2023aerialvln} and OpenFly~\cite{gao2026openfly}, this paired subset covers clear, rain, snow, fog, and low-light conditions.
Paired clear and adverse observations provide supervision for learning scene and weather representations.
We evaluate weather representation, future-observation prediction, and closed-loop navigation in simulation.
The system comparisons characterize performance under the reported protocol; completed trained controls leave isolated weather-module gains unresolved, and quantitative real-world validation remains pending.
Our code and dataset will be publicly available.

\begin{figure*}[!t]
  \centering
  \includegraphics[width=\textwidth,pagebox=cropbox,clip]{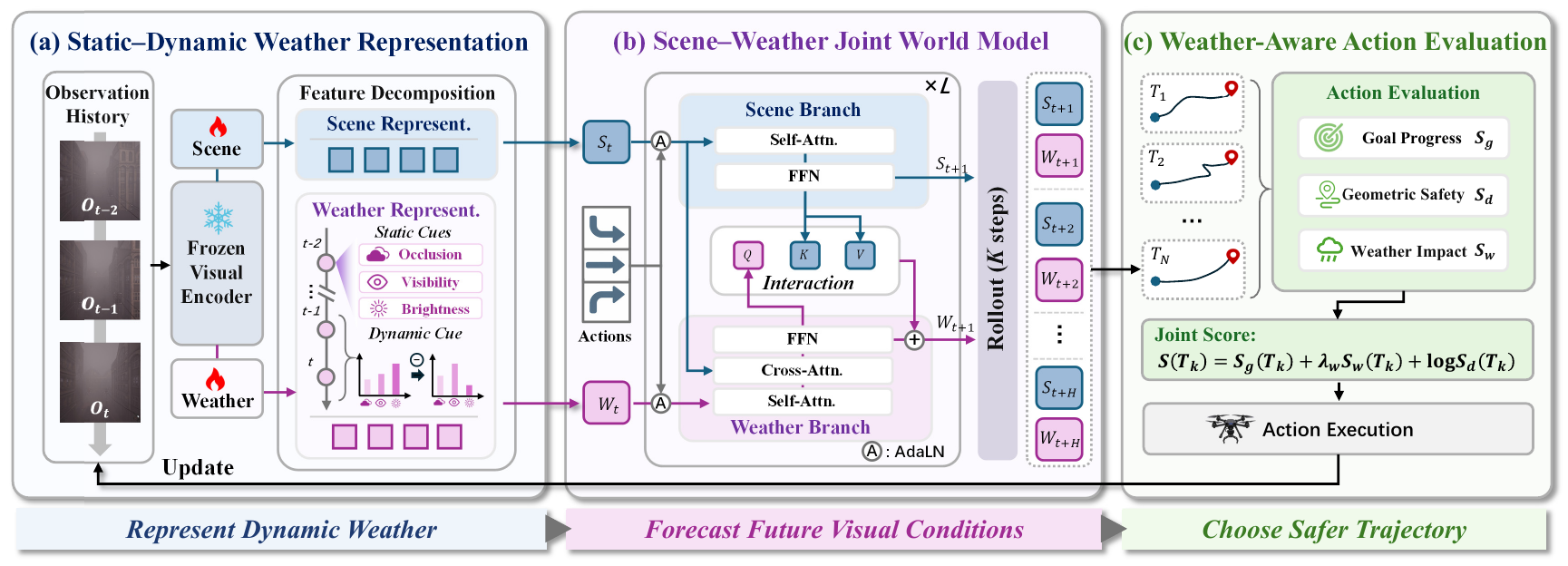}
  \caption{\textbf{WAVE-Nav architecture.} (a) SDWR separates scene and weather tokens; (b) SW-JWM predicts their action-conditioned evolution; (c) WAAE evaluates goal progress, depth-based safety, and weather impact to select the next action.}
  \label{fig:method_overview}
\end{figure*}

\section{Related Work}
\label{sec:related-work}

\subsection{UAV Goal Navigation}
\label{sec:visual-goal-navigation}

UAV goal navigation combines visual perception and action planning to reach specified targets.
Early approaches emphasize perception-aware control and obstacle avoidance: PAMPC~\cite{falanga2018pampc} incorporates perception objectives into model predictive control, while DroNet~\cite{loquercio2018dronet} predicts steering commands and collision probabilities.
In learned visual navigation, NoMaD~\cite{sridhar2024nomad} uses diffusion policies for image-goal reaching and exploration.
Recent aerial benchmarks broaden the goal specification: AerialVLN~\cite{liu2023aerialvln} and OpenFly~\cite{gao2026openfly} study language-guided flight, while UAV-ON~\cite{xiao2025uavon} uses semantic object goals.
For long-horizon navigation, APEX~\cite{zhang2026apex} employs spatial-semantic memory for action selection, and OctMem-Agent~\cite{zhou2026octmem} organizes observations in a hierarchical octree for exploration and target localization.
These advances motivate effective perception, memory, and planning for aerial agents.
We focus on image-specified goals under adverse conditions, explicitly considering how visual degradation changes along candidate routes.

\subsection{Perception under Adverse Weather}
\label{sec:adverse-condition-navigation}

Restoration and weather-invariant representations mitigate visual interference.
FIFO~\cite{lee2022fifo} learns fog-invariant features; AdaDCP~\cite{bi2025adadcp} uses frequency priors for clear-to-adverse segmentation generalization.
TransWeather~\cite{valanarasu2022transweather} and weather-general/weather-specific feature learning~\cite{zhu2023weathergeneral} restore images across degradation types.
ViWS-Net~\cite{yang2023viwsnet} uses video observations, while FlowDec~\cite{zhang2026flowdec} restores navigation observations using degradation history and the preceding action.

Other methods use current weather cues to adapt perception or control.
WeatherPrompt~\cite{wen2025weatherprompt} uses weather descriptions to gate visual channels and fuse image--text features for UAV geo-localization.
WPD~\cite{tian2026wpd} uses weather prompts for feature transformations in zero-shot adverse-condition depth estimation.
Pan \etal~\cite{pan2025weatheraggregation} adapt segmentation features using Fourier-domain weather characteristics.
For driving, SADWA~\cite{kim2025sadwa} recognizes fine-grained weather and road conditions in real time.
E2ETrADS~\cite{spanogianopoulos2026e2etrads} learns a driving policy from an expert with weather-adaptive model predictive control.
These methods inform current perception or control without explicitly forecasting future visual degradation under candidate UAV actions.
RealWeather~\cite{ning2026realweather} models weather dynamics for scene-faithful driving-video translation.
We predict degradation along candidate aerial trajectories to guide navigation.

\subsection{World Models for Predictive Navigation}
\label{sec:world-models-for-navigation}

World models support planning through action-conditioned dynamics prediction.
DreamerV3~\cite{hafner2025dreamerv3} learns policies through latent imagination; AirDreamer~\cite{liu2026airdreamer} applies world-model learning to drone navigation.
MAD~\cite{zhang2026mad} grounds dynamics in occupancy and visibility maps, while WorldFly~\cite{zheng2026worldfly} couples future-video and action generation.
SearchWorld~\cite{ji2026searchworld} combines spatial memory with value-guided imagination for object search.

NWM~\cite{bar2025nwm} ranks and optimizes trajectories through action-conditioned visual prediction.
ANWM~\cite{zhang2025anwm} projects future frames for aerial rollouts; UA-NWM~\cite{zhu2026uanwm} scores prediction--goal discrepancies unexplained by its learned uncertainty subspace.
We represent current degradation and its temporal changes as an explicit weather state, jointly forecasting scene and weather features to evaluate candidate trajectories.

\section{Method}
\label{sec:method}

\subsection{Task Formulation and Overview}
\label{sec:method_overview}
Navigation under changing weather requires linking what the UAV observes to how the scene and its visual degradation will evolve under an action.
We study image-goal UAV navigation with an RGB history $\mathcal O_t=\{O_{t-C+1},\ldots,O_t\}$ and a goal image $O_g$.
An action $a_t=[\Delta x_f,\Delta y_r,\Delta z_d,\Delta\psi]$ specifies translation and yaw in the forward--right--down body frame.
Following Fig.~\ref{fig:method_overview}(c), we write each candidate action sequence as $T_k=(a_{k,1},\ldots,a_{k,H})$, for $k=1,\ldots,N$.
The controller predicts $H$ steps, selects $T^\star$, executes its first action, and updates the observation history.
Goal coordinates supply training labels and evaluation only; auxiliary depth supports geometric screening outside the RGB world model.

WAVE-Nav has three stages (Fig.~\ref{fig:method_overview}(a--c)).
Static--Dynamic Weather Representation (SDWR) maps $\mathcal O_t$ to scene tokens $S_t$ and weather tokens $W_t$.
The Scene--Weather Joint World Model (SW-JWM) takes these histories and $T_k$ to predict future scene and weather states.
Weather-Aware Action Evaluation (WAAE) scores each rollout using goal progress $S_g$, geometric safety $S_d$, and weather impact $S_w$.
Subscripts distinguish scene states $S_t$ from the trajectory score $S(T)$.

\subsection{Static--Dynamic Weather Representation}
\label{sec:weather_representation}
SDWR separates scene content from spatial weather degradation and its temporal variation, producing scene tokens $S_t$ and weather tokens $W_t$ (Fig.~\ref{fig:method_overview}(a)).

\begin{figure}[!t]
  \centering
  \includegraphics[width=\linewidth,pagebox=cropbox,clip]{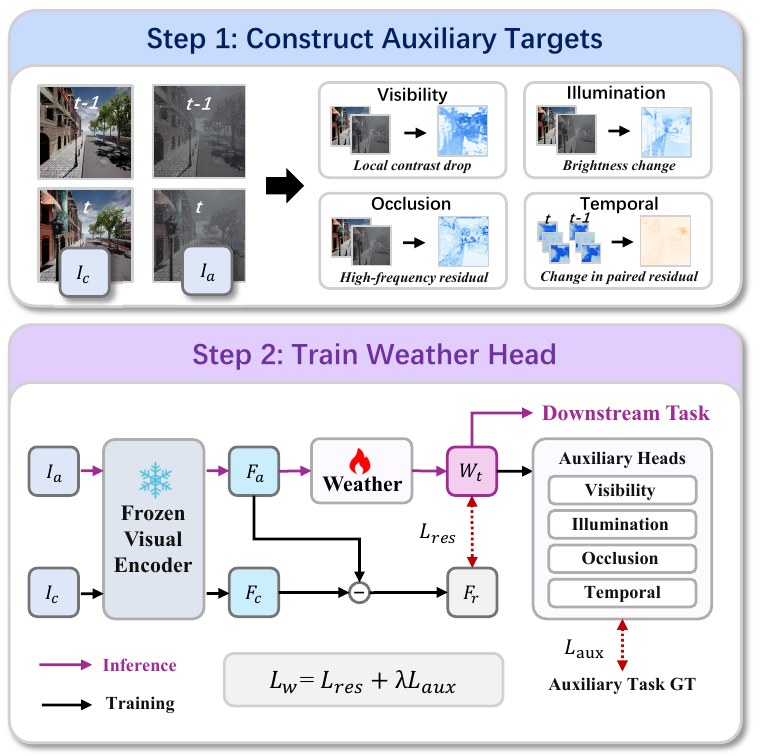}
  \caption{\textbf{SDWR training supervision.} Pose- and time-aligned clear/adverse observations construct visibility, illumination, occlusion, and temporal weak targets.}
  \label{fig:sdwr_supervision}
\end{figure}

\paragraph{Scene branch.}
A shared frozen visual encoder produces patch features $F_t=E(O_t)$, and a spatial adapter maps them to $U_t$.
The scene branch subtracts the weather residual $R_t^w$ estimated below and compresses the remaining content into $S_t$ for scene prediction and goal matching.

\paragraph{Weather branch: Step 1.}
Figure~\ref{fig:sdwr_supervision} constructs four weak targets from aligned clear/adverse pairs $(I_c,I_a)$.
Visibility uses normalized local luminance standard-deviation attenuation from $9\times9$ average pooling after gain compensation; illumination uses absolute log differences of patch-mean linear luminance.
Occlusion uses the magnitude of a $15\times15$ average-pooling high-pass filter on the compensated absolute residual; temporal variation uses absolute adjacent-frame differences of that residual.
Adaptive average pooling and clipping to $[0,1]$ yield patch-level visual proxies.

\paragraph{Weather branch: Step 2.}
The same encoder gives $F_a=E(I_a)$ and $F_c=E(I_c)$, with paired residual $F_r=F_a-F_c$.
The weather head combines static and dynamic responses:
\begin{equation}
M_t^{1:3}=\sigma(g_s(U_t)),\qquad
M_t^4=\sigma(g_\tau(|U_t-U_{t-1}|)).
\label{eq:degradation_maps}
\end{equation}
Channels 1--3 encode the three within-frame cues; channel 4 captures adjacent-frame variation and is zero for the first history frame.
Dynamic responses may include camera motion because no motion compensation is applied.

Feature gating and token compression then give
\begin{equation}
\begin{aligned}
m_t&=1-\prod_{j=1}^{4}(1-M_t^j),\quad R_t^w=m_t\odot g_r(U_t),\\
S_t&=\mathcal C_s(F_t-R_t^w),\quad W_t=\mathcal C_w(R_t^w).
\end{aligned}
\label{eq:representation}
\end{equation}
The gate is broadcast across feature channels; $\mathcal C_s$ and $\mathcal C_w$ compress scene features and the weather residual, respectively.
Both static and dynamic cues contribute to $W_t$.
In the lower part of Fig.~\ref{fig:sdwr_supervision}, residual loss $L_{\mathrm{res}}$ uses $F_r$ as auxiliary supervision for the weather representation, while four auxiliary heads predict the Step~1 targets.
Clear pairs and auxiliary targets are needed only for training; at inference, RGB history directly supplies the scene and weather token histories for SW-JWM.

\subsection{Scene--Weather Joint World Model}
\label{sec:joint_world_model}
SW-JWM predicts how scene content and visual weather evolve under each candidate action sequence.
The module in Fig.~\ref{fig:method_overview}(b) comprises a scene branch, a weather branch, and their interaction, followed by recurrent rollout.
Let $\mathcal S_{h-1}$ and $\mathcal W_{h-1}$ denote the sliding token histories before step $h$ of candidate $T_k$.

\paragraph{Scene and weather branches.}
The upper branch processes scene history through self-attention and feed-forward layers~\cite{vaswani2017attention}.
Action-conditioned AdaLN~\cite{peebles2023dit} incorporates $a_{k,h}$, yielding a proposal $\bar S_{t+h}$ that describes scene evolution under the candidate motion.
The lower branch combines weather history with embedded actions through causal self-attention, scene cross-attention, and feed-forward layers.
Weather supplies the queries and scene supplies the keys and values, as indicated by the $Q/K/V$ paths in Fig.~\ref{fig:method_overview}(b).
The two proposals are
\begin{equation}
\begin{aligned}
\bar S_{t+h}&=\mathcal F_s(\mathcal S_{h-1},a_{k,h}),\\
\bar W_{t+h}&=\mathcal F_w(\mathcal W_{h-1},\mathcal S_{h-1},a_{k,h}).
\end{aligned}
\label{eq:dual_dynamics}
\end{equation}
The functions include action normalization and conversion of residual predictions to absolute states; candidate superscripts are omitted here.

\paragraph{Interaction.}
The block $\mathcal I$ exchanges information between both proposals through stacked cross-attention layers conditioned on the action, then updates the states:
\begin{equation}
\begin{aligned}
(\Delta S,\Delta W)&=\mathcal I(\bar S_{t+h},\bar W_{t+h},a_{k,h}),\\
S_{t+h}&=\bar S_{t+h}+\gamma_s\Delta S,\\
W_{t+h}&=\bar W_{t+h}+\Delta W.
\end{aligned}
\label{eq:joint_transition}
\end{equation}
The reported checkpoint uses $\gamma_s=0$: internal bidirectional exchange refines weather while preserving the pretrained scene rollout; $\gamma_s=1$ also writes back scene corrections in the ablation.

\paragraph{Rollout.}
The updated $S_{t+h},W_{t+h}$ enter their respective sliding histories before processing $a_{k,h+1}$.
Repeating this update for $H$ steps yields the paired predictions $S_{t+1:t+H}^{(k)},W_{t+1:t+H}^{(k)}$ shown after the interaction module in Fig.~\ref{fig:method_overview}(b).
Neither branch receives the goal image; feature reconstruction and training details are in the supplementary material.

\subsection{Weather-Aware Action Evaluation}
\label{sec:wage}
WAAE ranks candidate rollouts by goal progress, geometric safety, and weather impact, as shown in Fig.~\ref{fig:method_overview}(c).
The three contributions share the final fitted progress readout.
For standardized feature groups $z_{i,k}$, write $u_{i,k}=\beta_i^\top z_{i,k}$, $i\in\{g,d,w\}$, with intercept $b$.
A common scale $\rho_k\geq0$ incorporates calibration, the action-length bound, and the causal stagnation guard; its exact definition is given in the supplementary material.

\paragraph{Goal progress $S_g$.}
The encoded goal $F_g=E(O_g)$ is compared with decoded future scene features.
Let $N(T_k)$ combine endpoint and intermediate goal costs with goal-regression and action-smoothness penalties.
Together with first-action scene--goal and navigation-context features, this gives
\begin{equation}
S_g(T_k)=-N(T_k)+\rho_k(b+u_{g,k}).
\label{eq:goal_progress_score}
\end{equation}

\paragraph{Geometric safety $S_d$.}
Available depth $D_{\leq t}$ supplies clearance and observed/historical support features for $u_{d,k}$, including rollout-clearance summaries.
With hard first-action feasibility $G_k\in\{0,1\}$, the safety factor is
\begin{equation}
S_d(T_k)=G_k\exp(\rho_k u_{d,k}).
\label{eq:geometric_safety_score}
\end{equation}
Thus infeasible candidates receive $\log S_d=-\infty$.
The factor is not a collision probability; missing depth is marked as unknown.

\paragraph{Weather impact $S_w$.}
Pooled current and first-step weather tokens $(W_t,W_{t+1}^{(k)})$ interact with $a_{k,1}$, together with causal weather-forecast errors, to form $u_{w,k}$.
Their progress contribution is
\begin{equation}
S_w(T_k)=\rho_k u_{w,k}.
\label{eq:weather_impact_score}
\end{equation}
Higher values favor weather conditions that support the candidate's predicted progress.

\paragraph{Joint score and execution.}
Following Fig.~\ref{fig:method_overview}(c),
\begin{equation}
\begin{aligned}
S(T_k)&=S_g(T_k)+\lambda_w S_w(T_k)\\
&\quad+\log S_d(T_k),\\
k^\star&=\arg\max_k S(T_k),\\
a_t&=a_{k^\star,1}.
\end{aligned}
\label{eq:weather_cost}
\end{equation}
The selected sequence is $T^\star=T_{k^\star}$.
Weather weighting is included in the fitted readout, so $\lambda_w=1$ for the reported configuration.
The shared scale makes the three terms coordinated contributions; the supplementary material gives their exact correspondence to the implemented cost.
Structured CEM~\cite{rubinstein1999crossentropy} searches candidate sequences with local detours.
The controller executes the selected first action, obtains $O_{t+1}$, and replans; it stops if all candidates are infeasible.
\FloatBarrier

\section{Experiments}
\label{sec:experiments}

We evaluate weather representation, future-observation prediction, and closed-loop UAV navigation in simulation.
The experiments test what weather information is captured and how the complete system performs, including trained weather-path controls and an evaluator replacement; real-world validation remains pending.

\subsection{Dataset Construction}
\label{sec:exp_dataset}

\begin{figure}[!t]
\centering
\includegraphics[width=\linewidth,pagebox=cropbox,clip]{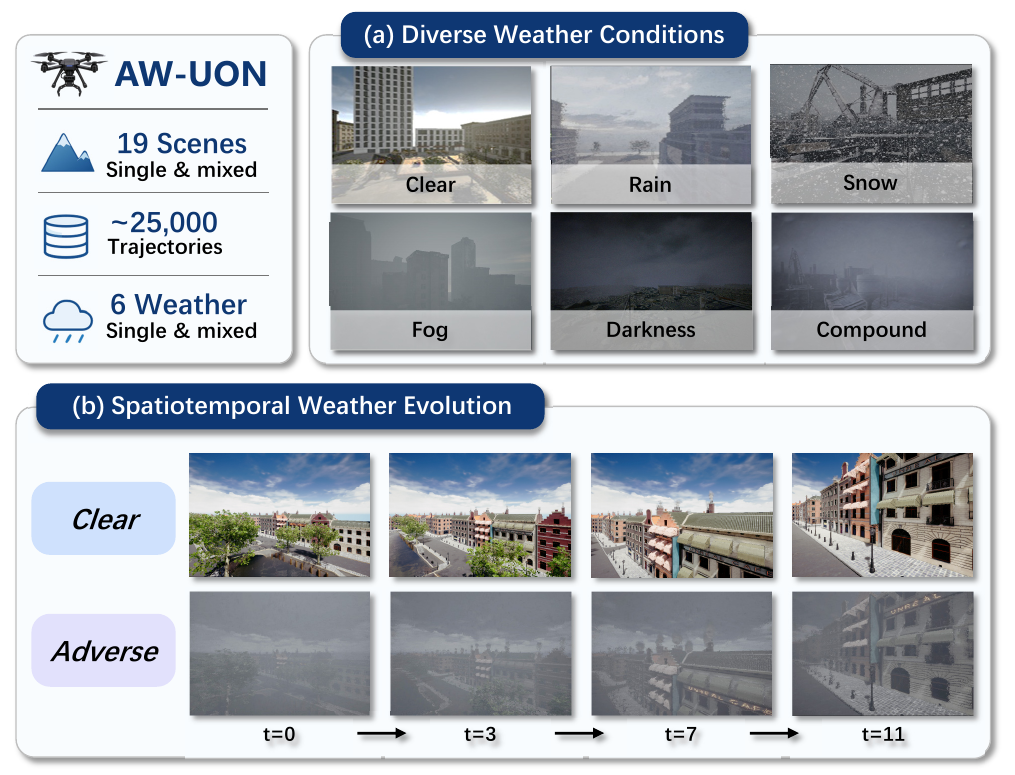}
\caption{\textbf{AW-UON overview.} (a) Six visual conditions. (b) Pose-aligned clear/compound-weather observations; the final clear frame is the image goal. Of 25,005 condition-specific sequences, 2,840 have compound weather. Representation and prediction use the 22,165-sequence five-condition subset; the navigation extension also includes compound weather.}
\label{fig:dataset_overview}
\end{figure}

Representation and prediction experiments use the five-condition paired subset of AW-UON, covering 19 AirSim scenes from AerialVLN~\cite{liu2023aerialvln} and OpenFly~\cite{gao2026openfly}.
Each route contains 12 aligned camera poses under clear, rain, snow, fog, and low-light conditions.
The final clear frame defines the goal; aligned clear/adverse observations supervise scene--weather decomposition.
Figure~\ref{fig:dataset_overview} summarizes the collection, and Table~\ref{tab:dataset_comparison} compares UAV navigation datasets by task type and multi-weather coverage.
AirGoal-10k~\cite{zhu2026uanwm} provides the closest image-goal navigation setting; AW-UON makes weather an explicit experimental axis through pose-aligned clear/adverse observations.

\begin{table}[!b]
\centering
\caption{Comparison of UAV outdoor navigation datasets}
\label{tab:dataset_comparison}
\label{tab:exp_dataset}
\footnotesize
\setlength{\tabcolsep}{2pt}
\begin{tabular*}{\columnwidth}{@{\extracolsep{\fill}}lllcc@{}}
\toprule
Dataset & Source & Task & Weather & \# Weather \\
\midrule
AerialVLN~\cite{liu2023aerialvln} & ICCV '23 & VLN & $\times$ & -- \\
OpenFly~\cite{gao2026openfly} & ICLR '26 & VLN & $\times$ & -- \\
UAV-ON~\cite{xiao2025uavon} & MM '25 & Goal nav. & $\times$ & -- \\
CityNav~\cite{lee2025citynav} & ICCV '25 & VLN & $\times$ & -- \\
AirGoal-10k~\cite{zhu2026uanwm} & arXiv '26 & Goal nav. & $\times$ & -- \\
\midrule
\textbf{AW-UON (ours)} & This work & Goal nav. & $\checkmark$ & \textbf{6} \\
\bottomrule
\end{tabular*}
\end{table}

\begin{table*}[!t]
\centering
\caption{Comparison of UAV navigation methods on the AW-UON benchmark. The top section shows results of 10 m as success, while the bottom section shows default 20 m results. Our method has greatly improved success rate while maintaining competitive time/step.
}
\label{tab:exp_navigation}
\footnotesize
\setlength{\tabcolsep}{1.8pt}
\begin{tabular*}{\textwidth}{@{\extracolsep{\fill}}llrrrrrr>{\columncolor{gray!15}}r>{\columncolor{gray!15}}r>{\columncolor{gray!15}}r>{\columncolor{gray!15}}r@{}}
\toprule
& & \multicolumn{7}{c}{Success rate ($\uparrow$)} & CR ($\downarrow$) & SPL$_{\mathrm{lb}}$ ($\uparrow$) & Time/Step ($\downarrow$) \\
\cmidrule(lr){3-9}\cmidrule(lr){10-10}\cmidrule(lr){11-11}\cmidrule(l){12-12}
Method & Source & Clear & Rain & Snow & Fog & Low light & Compound & All & All & All & All \\
\midrule
\multicolumn{12}{l}{\textbf{Additional 10 m comparison}} \\
NoMaD~\cite{sridhar2024nomad} & ICRA '24 & 19.44\% & 15.28\% & 23.61\% & 29.17\% & 1.39\% & 13.46\% & 17.23\% & 38.11\% & 14.26\% & 89.97\,ms \\
FlowNav~\cite{gode2025flownav} & IROS '25 & 27.78\% & 23.61\% & 16.67\% & 30.56\% & 9.72\% & 19.23\% & 21.36\% & 41.50\% & 18.44\% & 68.96\,ms \\
NWM~\cite{bar2025nwm} & CVPR '25 & 4.35\% & 0.00\% & 12.00\% & 8.70\% & 0.00\% & 5.71\% & 5.23\% & 49.67\% & 4.32\% & 139.41\,s \\
UA-NWM~\cite{zhu2026uanwm} & arXiv '26 & 13.89\% & 9.72\% & 18.06\% & 16.67\% & 9.72\% & 9.62\% & 13.11\% & 45.87\% & 10.50\% & 1.13\,s \\
SearchWorld~\cite{ji2026searchworld} & arXiv '26 & 14.58\% & 16.67\% & 15.97\% & 20.14\% & 13.19\% & 17.31\% & 16.26\% & 14.27\% & 34.10\% & 0.13\,s \\
\midrule
\textbf{WAVE-Nav (ours)} & This work & \textbf{30.56\%} & \textbf{29.17\%} & \textbf{30.56\%} & \textbf{31.94\%} & \textbf{19.44\%} & \textbf{26.92\%} & \textbf{28.16\%} & \textbf{9.95\%} & \textbf{24.95\%} & 2.28\,s \\
\midrule
\multicolumn{12}{l}{\textbf{Default 20 m protocol}} \\
NoMaD & ICRA '24 & 50.00\% & 47.22\% & 48.61\% & 51.39\% & 13.89\% & 36.54\% & 41.50\% & 28.40\% & 31.66\% & 87.49\,ms \\
FlowNav & IROS '25 & 52.78\% & 56.94\% & 51.39\% & 56.94\% & 43.06\% & 53.85\% & 52.43\% & 27.18\% & 41.59\% & 75.22\,ms \\
NWM & CVPR '25 & 45.83\% & 40.28\% & 36.11\% & 38.89\% & 33.33\% & 32.69\% & 38.11\% & 26.70\% & 27.90\% & 113.98\,s \\
UA-NWM & arXiv '26 & 50.00\% & 40.28\% & 38.89\% & 36.11\% & 30.56\% & 36.54\% & 38.83\% & 32.77\% & 29.00\% & 1.08\,s \\
SearchWorld & arXiv '26 & 45.83\% & 41.67\% & 41.67\% & 43.06\% & 40.28\% & 42.31\% & 42.48\% & 33.93\% & 23.30\% & 0.14\,s \\
\midrule
\textbf{WAVE-Nav (ours)} & This work & \textbf{72.22\%} & \textbf{56.94\%} & \textbf{56.94\%} & \textbf{61.11\%} & \textbf{48.61\%} & \textbf{57.69\%} & \textbf{\oursSRtwenty} & \textbf{\oursCRtwenty} & \textbf{\oursSPLtwenty} & 2.28\,s \\
\bottomrule
\end{tabular*}
\end{table*}

Weather rendering and appearance postprocessing vary visual degradation, without simulating calibrated aerodynamic disturbances.
Weather severity is sampled per route/condition and held fixed within each sequence.
AW-UON contains 25,005 condition-specific trajectories; its 2,060-trajectory test split includes 360 trajectories per single condition and 260 compound-weather trajectories.
The remaining 22,945 trajectories form the training and validation splits, keeping all weather variants of each source route together.
Source-route identities and $20\times20\times10$ m goal-grid clusters are disjoint across splits, but scene identities are shared.
Action normalization uses only clear training routes; compound-weather sequences are excluded from the representation and prediction experiments reported here.

\subsection{Experimental Setup}
\label{sec:exp_setup}
We use frozen DINOv3~\cite{simeoni2025dinov3}, four-frame histories, eight-step prediction, and 32 scene/eight weather tokens of dimension 384.
CEM scores 128 entries (three rounds of 32 proposals plus 32 detours); only the selected first action executes.
Flights use zero wind; Table~\ref{tab:airsim_settings} lists AirSim settings.

\begin{table}[!ht]
\centering
\caption{AirSim simulation and flight settings.}
\label{tab:airsim_settings}
\footnotesize
\setlength{\tabcolsep}{3pt}
\begin{tabular*}{\columnwidth}{@{\extracolsep{\fill}}ll@{}}
\toprule
Parameter & Setting \\
\midrule
Vehicle & SimpleFlight multirotor \\
Physics engine & FastPhysicsEngine \\
Camera resolution & 512\,$\times$\,512 pixels \\
Flight speed limit & 2 m/s \\
Translation limit per action & 5.5 m \\
Yaw limit per action & 18$^\circ$ \\
Maximum actions per episode & 20 \\
\bottomrule
\end{tabular*}
\end{table}

We report SR, CR, and conservative SPL lower bounds~\cite{anderson2018evaluation} at 20 m; Table~\ref{tab:exp_navigation} additionally compares native 10 m stopping.
Navigation comparisons and ablations use 2060 tasks (360 per single condition, 260 compound), counting failures and unresolved outcomes.
This exploratory regression benchmark was used during development, with compound tasks reusing validation geometries.
WAVE-Nav uses auxiliary simulator depth; SearchWorld uses RGB-D/pose, and the other baselines use RGB.
Navigation uses the legacy checkpoint; trained controls use retrained checkpoints.
Further training and evaluation details appear in Sec.~A.

\subsection{Comparison with State-of-the-Art Methods}
\label{sec:exp_main}

\paragraph{Navigation Performance Comparison.}
\label{sec:exp_comparison}
Table~\ref{tab:exp_navigation} shows that WAVE-Nav achieves the highest overall success rate and the lowest collision rate under both stopping criteria.
Success decreases across methods under stricter stopping, indicating that precise goal approach remains challenging.
The higher success of WAVE-Nav is consistent with evaluating candidate motions using predicted scene--weather states and goal-progress cues.
This allows action selection to account for both target advancement and anticipated observation quality.
Auxiliary depth screening rejects geometrically infeasible first actions, while slower, feedback-controlled execution may further contribute to the lower collision rate.
These factors provide a plausible explanation for the observed success--safety balance, although the complete-system comparison does not isolate their individual contributions.

\begin{figure*}[!t]
\centering
\includegraphics[width=\textwidth]{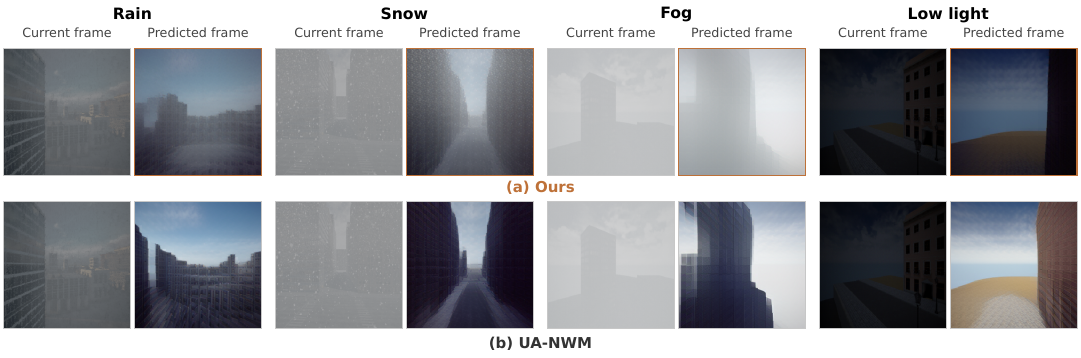}
\caption{\textbf{Weather-state prediction comparison.} Current frames and four-step forecasts ($t+4$) under rain, snow, fog, and low light, from left to right. (a) WAVE-Nav; (b) UA-NWM. Both models use identical histories, recorded physical actions, and a shared frozen RAEv2 decoder; goal and future images are excluded. Selected examples highlight weather appearance; geometry remains approximate.}
\label{fig:exp_prediction}


\par\medskip
\includegraphics[width=\textwidth,pagebox=cropbox,clip]{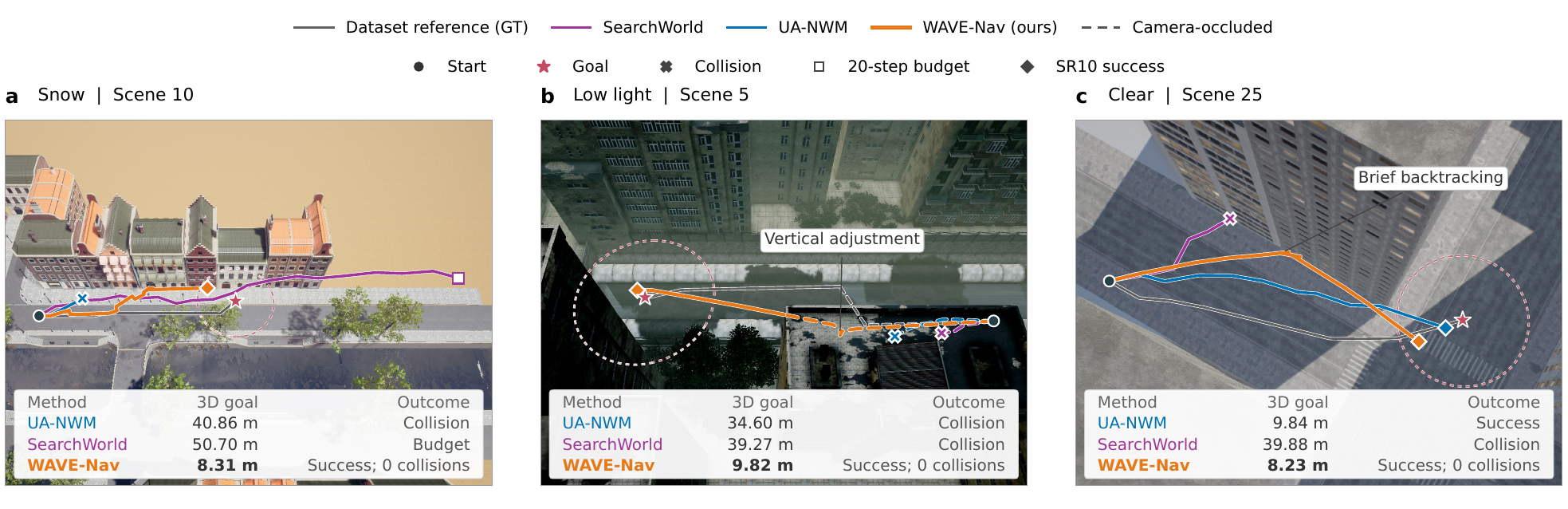}
\caption{\textbf{Simulation trajectory comparison.} Recorded flights in (a) snow, Scene 10; (b) low light, Scene 5; and (c) clear, Scene 25, on clear reference views. Gray: dataset paths; colors: methods; dashes: camera occlusion. Insets give final 3D goal distance and outcome (success within 10 m). WAVE-Nav adjustments are retained; its logs record no collisions.}
\label{fig:exp_trajectories}

\end{figure*}

\paragraph{World-Model Prediction Comparison.}
\label{sec:exp_prediction}
Figure~\ref{fig:exp_prediction} shows more faithful weather appearance in WAVE-Nav's four-step forecasts: snow particles, fog-induced contrast loss, and low illumination are retained.
UA-NWM tends to remove these effects or brighten the scene; WAVE-Nav also preserves more rain-induced veiling.
This is consistent with jointly forecasting scene content and weather, although geometry and texture remain approximate.

A separate matched evaluation uses 16 test routes, eight scenes, five conditions, and horizons $h\in\{1,2,4,8\}$ against recorded future frames.
Mean same-condition PSNR improves by 1.945 dB (95\% route-clustered bootstrap interval: 1.307--2.606) and SSIM by 0.0878 (0.0720--0.1036).
Adverse-only gains are 2.424 dB and 0.1071, respectively, supporting better future-observation fidelity; clear-scene recovery remains mixed.

\paragraph{Simulation Comparison.}
Figure~\ref{fig:exp_trajectories} compares recorded flights in three environments.
In (a), WAVE-Nav follows the street toward the goal; UA-NWM collides early, while SearchWorld approaches then moves away until budget exhaustion.
In (b), WAVE-Nav turns into the open passage, whereas both baselines collide near the starting structure.

In (c), WAVE-Nav and UA-NWM reach the goal through collision-free approaches, while SearchWorld diverges toward a building and collides.
These paths are consistent with WAVE-Nav balancing goal progress and depth-based first-action clearance.
The selected cases illustrate progress and clearance failures, without isolating weather modeling from sensing and execution differences.

\begingroup
\setlength{\intextsep}{4pt}
\setlength{\abovecaptionskip}{4pt}

\subsection{Ablation Studies}
\label{sec:exp_ablation}

\begin{table}[H]
\centering
\caption{Ablation study of SDWR, SW-JWM, and WAAE evaluated using SR, SPL, and CR. $\checkmark$: retained; $\times$: removed. Removing SDWR also disables weather prediction. Controls use retrained checkpoints; the full-system row uses the legacy checkpoint and is not a matched control reference. SPL values are conservative lower bounds. Weather-specific results appear in Table~6.}
\label{tab:exp_module_ablation}
\footnotesize
\setlength{\tabcolsep}{2pt}
\begin{tabular*}{\columnwidth}{@{\extracolsep{\fill}}cccrrr@{}}
\toprule
SDWR & SW-JWM & WAAE & SR ($\uparrow$) & SPL ($\uparrow$) & CR ($\downarrow$) \\
\midrule
$\times$ & $\times$ & $\checkmark$ & 57.52\% & 47.31\% & 6.31\% \\
$\checkmark$ & $\times$ & $\checkmark$ & 57.04\% & 47.20\% & 5.34\% \\
$\checkmark$ & $\checkmark$ & $\times$ & 53.40\% & 40.70\% & 4.85\% \\
$\checkmark$ & $\checkmark$ & $\checkmark$ & \textbf{\oursSRtwenty} & \textbf{\oursSPLtwenty} & \textbf{\oursCRtwenty} \\
\bottomrule
\end{tabular*}
\end{table}

\paragraph{Overall ablations.}
Table~\ref{tab:exp_module_ablation} removes SDWR by using raw DINO features without the weather pathway.
Weather-prediction removal retains observed weather but disables forecasting and joint updates.
WAAE is replaced by H8 scene--goal scoring, retaining the world model and hard depth screening.
Against the matched retrained Full reference, the weather controls show little success change, leaving isolated weather gains unresolved.
The WAAE replacement reduces both success and collisions, indicating a trade-off between goal completion and collision avoidance.

\begin{table}[H]
\centering
\caption{Within-module comparisons between SDWR, SW-JWM, and WAAE.}
\label{tab:exp_component_ablation}
\footnotesize
\setlength{\tabcolsep}{1.5pt}
\begin{tabular*}{\columnwidth}{@{\extracolsep{\fill}}lrrr@{}}
\toprule
Module / configuration & SR ($\uparrow$) & SPL ($\uparrow$) & CR ($\downarrow$) \\
\midrule
\multicolumn{4}{l}{\textit{1. SDWR: degradation cues}} \\
Static only & 58.01\% & 47.21\% & 7.28\% \\
Dynamic only & 58.25\% & 47.54\% & 6.55\% \\
Static + dynamic & \textbf{\oursSRtwenty} & \textbf{\oursSPLtwenty} & \textbf{\oursCRtwenty} \\
\midrule
\multicolumn{4}{l}{\textit{2. SW-JWM: scene write-back}} \\
With scene write-back & 58.25\% & 47.51\% & 6.55\% \\
Without scene write-back & \textbf{\oursSRtwenty} & \textbf{\oursSPLtwenty} & \textbf{\oursCRtwenty} \\
\midrule
\multicolumn{4}{l}{\textit{3. WAAE: evaluation cues}} \\
w/o explicit goal guidance & 53.64\% & 44.55\% & 7.77\% \\
w/o depth geometry & 54.61\% & 44.24\% & 26.70\% \\
w/o weather influence & 57.77\% & 47.03\% & 6.07\% \\
\bottomrule
\end{tabular*}
\end{table}

\paragraph{Within-module ablations.}
Table~\ref{tab:exp_component_ablation} examines the internal module designs.
In SDWR, static cues describe within-frame degradation, while temporal cues capture changes between observations.
Their combination gives modestly higher success and SPL than either cue alone.
The small differences are consistent with complementary evidence in this checkpoint, without establishing an architectural advantage under matched retraining.
The write-back comparison favors preserving the pretrained scene rollout while restricting corrections to weather states.
Within WAAE, removing explicit goal guidance lowers success, consistent with its role in directing actions toward the target.
Removing the depth pathway lowers success and markedly increases collisions, supporting the importance of geometric feasibility in the evaluated configuration.
This intervention removes both hard screening and depth-derived scoring cues, so its effect concerns the complete depth pathway.
Removing explicit weather inputs improves success, leaving their additional scoring benefit unresolved.

\subsection{Real-World Demonstration}
\label{sec:exp_real_world}

Practical constraints prevented outdoor trials in adverse weather, so we constructed an indoor approximation using arranged obstacles and artificial fog.
The UAV was tasked with locating and approaching a water bottle in this cluttered environment (Fig.~\ref{fig:exp_real_world}).
WAVE-Nav combines scene--weather representation, candidate-state prediction, and action evaluation to consider goal progress, visual degradation, and geometric feasibility.

The UAV first moved forward-right to bypass the tree obstructing its initial direction.
After clearing the tree, it moved forward-left to avoid nearby obstacles and the fog-obscured region.
It then turned forward-right to bypass the table and denser fog while approaching the target bottle.
These maneuvers are consistent with jointly considering obstacle clearance, observation quality, and target progress during replanning.
The demonstration illustrates the navigation workflow in an indoor approximation; quantitative outdoor validation remains pending.

\begin{figure}[H]
\centering
\includegraphics[width=\columnwidth,pagebox=cropbox,clip]{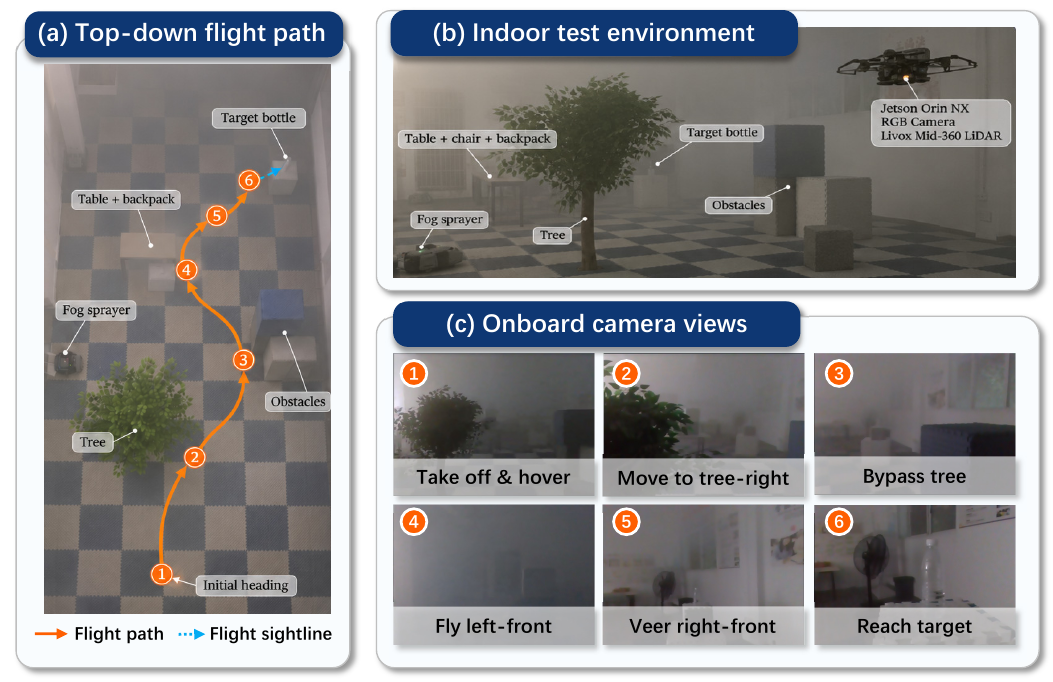}
\caption{\textbf{Real-UAV demonstration.} (a) Top-down view and flight path toward the target bottle. (b) Flight platform, onboard computer and sensors, and indoor test environment. (c) Six onboard RGB views along the route. Hardware values are supplied specifications, not measured flight-performance results.}
\label{fig:exp_real_world}
\end{figure}
\endgroup

\section{Conclusion and Discussion}
\label{sec:conclusion}

We present WAVE-Nav for UAV image-goal navigation, treating visual weather degradation as an explicit planning state to forecast future observations under candidate actions.
SDWR captures static degradation and temporal variation; SW-JWM predicts scene--weather features; WAAE evaluates candidates using weather, goal progress, and geometry.
AW-UON provides over 25,000 trajectories across 19 environments under single and mixed adverse conditions.
WAVE-Nav achieves the highest overall success and lowest collision rates among evaluated baselines under both stopping criteria, reaching \oursSRtwenty{} success and \oursCRtwenty{} collisions at 20 m.
Against UA-NWM, matched future-observation tests show mean gains of 1.945 dB PSNR and 0.0878 SSIM, supporting improved forecast fidelity.
The indoor UAV demonstration with artificial fog illustrates the integrated navigation workflow in cluttered surroundings.
Matched weather-path controls nevertheless leave the independent navigation benefit of weather forecasting unresolved.
Quantitative evaluation uses shared simulation scenes, auxiliary depth, and zero wind, leaving outdoor physical-weather robustness untested.
Unseen-scene evaluation and real flights with onboard sensing would assess transfer; controlled action-ranking tests would examine the contribution of predicted weather.

\clearpage
\section*{LLM Usage Statement}
ChatGPT (OpenAI) is used to polish the manuscript and refine author-written code. The authors take full responsibility for all submitted content.

{
    \small
    \bibliographystyle{ieeenat_fullname}
    \bibliography{main}
}

\end{document}